\documentclass[11pt]{article}

\usepackage[margin=1in]{geometry}
\usepackage{amsmath,amssymb}
\usepackage{booktabs}
\usepackage{microtype}
\usepackage[htt]{hyphenat}   
\usepackage{graphicx}       
\usepackage[hidelinks]{hyperref}
\usepackage{listings}
\newcommand{\lean}[1]{\texttt{#1}}
\newcommand{\doi}[1]{\href{https://doi.org/#1}{\texttt{doi:\detokenize{#1}}}}

\title{LeanASP: An Executable and Cross-Checked \\
Formalisation of the Stable-Model Semantics in Lean~4}
\author{
  Nelson Higuera Ruiz\\[0.45em]
  {\normalsize Centro Nacional de Inteligencia Artificial (CENIA)}\\[0.15em]
  {\normalsize Santiago, Chile}
}
\date{\today}

\begin{document}
\maketitle

\begin{abstract}
We present \textsc{LeanASP}, a self-contained formalisation of the propositional
stable-model semantics of Answer Set Programming in Lean~4, using only the
standard library and containing no \lean{sorry}. Every definition in the
development is executable, and every semantics in the chain
\[
  \text{reduct} \;\to\; \text{completion} \;\to\; \text{loop formulas}
  \;\to\; \text{here-and-there} \;\to\; \text{extensions}
\]
is proved to agree with the others: Gelfond--Lifschitz in minimality form,
Fages' tightness theorem, Lin--Zhao in its proper loop form, Pearce's
equilibrium characterisation, strong equivalence as here-and-there equivalence
(Lifschitz--Pearce--Valverde), and the Lifschitz--Turner splitting theorem.
The definitions compute, so the development also serves as an ASP solver: it
enumerates answer sets, exports to \lean{clingo} syntax, propagates through the
well-founded window, and its output is cross-checked element-by-element against
\lean{clingo} on a suite of worked examples and puzzles.
\end{abstract}

\section{Motivation}

Answer Set Programming rests on a small number of classical results: the
Gelfond--Lifschitz reduct~\cite{GL88}, Fages' tightness theorem~\cite{Fag94},
Lin and Zhao's loop formulas~\cite{LZ04}, Pearce's equilibrium
characterisation~\cite{Pea97}, the Lifschitz--Pearce--Valverde theorem on
strong equivalence~\cite{LPV01}, and the Lifschitz--Turner splitting
theorem~\cite{LT94}.
These are individually well understood, but their mutual consistency is usually
taken on faith: a bug in the reduct, a subtly wrong notion of loop, or a
mismatched clause in the completion is invisible until a solver behaves oddly.

A formalisation makes that consistency checkable, and forbids the shortcuts
prose proofs allow: unstated finiteness, implicit normal forms, dropped cases.

\paragraph{Contributions.}
\begin{enumerate}
  \item A Lean~4 development of the propositional stable-model semantics in
        which every definition is executable, containing no \lean{sorry}, and
        using no dependency beyond the Lean standard library.
  \item Machine-checked proofs of the classical characterisations listed in
        the abstract --- over Clark's completion~\cite{Cla78} --- including all
        three forms of the Lin--Zhao result and both directions of the
        strong-equivalence characterisation.
  \item Beyond the textbook core: disjunctive programs, choice rules,
        cardinality and weight constraints, arbitrary aggregates, a many-sorted
        grounder with safety, derivation certificates, and renaming invariance
        --- all executable, and cross-checked against a solver.
\end{enumerate}

\section{The development}

The development is 19 modules, about 6{,}000 lines, and builds on
\lean{leanprover/lean4:v4.14.0} with no external libraries.

\begin{center}
\resizebox{\textwidth}{!}{%
\begin{tabular}{@{}ll@{}}
\toprule
Module & Content \\
\midrule
\lean{Core} & rules, programs, interpretations, reduct, immediate consequence, stable models \\
\lean{Theorems} & soundness and completeness of the enumerator, support, minimality, antichain \\
\lean{Completion} & supported models, tightness, Fages' theorem \\
\lean{Formula} & propositional syntax, the Clark completion as formulas \\
\lean{LoopFormulas} & Lin--Zhao in unfounded-set form \\
\lean{Dependency} & dependency graph, loops, Lin--Zhao over loops only \\
\lean{HT} & here-and-there logic, equilibrium models, a solver for arbitrary formula sets \\
\lean{StrongEquivalence} & strong equivalence $=$ here-and-there equivalence \\
\lean{Modularity} & positive programs, constraints, the splitting theorem \\
\lean{Alternating} & alternating fixpoint, well-founded approximation, pruned search \\
\lean{Disjunctive} & disjunctive heads, minimal-model semantics \\
\lean{Extensions} & choice rules, cardinality and weight bounds, aggregates \\
\lean{FirstOrder} & variables, many-sorted grounder, safety \\
\lean{Certificate} & derivation certificates and the \lean{asp\_check} tactic \\
\lean{Interner} & renaming invariance, atoms interned as \lean{Nat} \\
\lean{Notation}, \lean{Clingo} & surface syntax; export to \lean{clingo} \\
\lean{Examples}, \lean{Puzzles} & 12 worked examples; 4-queens, Hamiltonian path, blocks world \\
\bottomrule
\end{tabular}}
\end{center}

\paragraph{Executability.} The definitions are computable:
\lean{Program.stableModelsFast} enumerates answer sets, and
\begin{lstlisting}
def P : Program String :=
  [ "p" <-- [] | not ["q"], "q" <-- [] | not ["p"] ]
#eval P.stableModelsFast          -- [["q"], ["p"]]
example : IsStableModel P ["p"] := by asp_check
\end{lstlisting}

Three performance refinements are proved sound: the
immediate-consequence operator drops heads it already has; the least-model
computation exits at the fixpoint (\lean{leastModelFast\_equiv}); and the
enumerator fixes facts and chooses only among open heads
(\lean{stableModelsFast\_correct}).

\paragraph{Cross-checking.} \lean{scripts/crosscheck.sh} emits each example in
\lean{clingo}~\cite{Geb11,GebserKKS14} syntax and compares the answer sets element by
element; for programs whose open-head search is too large it compares counts. This is a
test and not a proof: it catches transcription errors between the Lean
definitions and the language practitioners use.

\section{What is proved}

\begin{center}
\resizebox{\textwidth}{!}{%
\begin{tabular}{@{}lll@{}}
\toprule
Layer & Theorem & Classical result \\
\midrule
Core & \lean{stableModels\_correct} & enumerator $=$ stable models \\
 & \lean{stable\_iff\_minimal\_reduct} & Gelfond--Lifschitz, minimality form \\
 & \lean{stable\_supported\_strong} & supportedness \\
 & \lean{stable\_antichain} & incomparability \\
Completion & \lean{stable\_of\_supportedModel\_tight} & Fages \\
 & \lean{stable\_iff\_sat\_completion\_of\_tight} & Fages, in terms of $\mathit{comp}(P)$ \\
Loops & \lean{stable\_iff\_sat\_completion\_loopFormulas} & Lin--Zhao, unfounded-set form \\
 & \lean{stable\_iff\_models\_and\_loops'} & Lin--Zhao, SCC loops \\
 & \lean{stable\_iff\_sat\_completion\_strictLoops} & Lin--Zhao, strict loops \\
HT & \lean{equilibrium\_iff\_stable} & Pearce \\
 & \lean{equilibriumModels\_correct} & solver for arbitrary formula sets \\
Equivalence & \lean{stronglyEquiv\_iff\_htEquiv} & Lifschitz--Pearce--Valverde, both \\
 & & directions; separating context constructed \\
 & \lean{stronglyEquiv\_of\_seEquivOn} & decides strong equivalence over a universe \\
Propagation & \lean{gamma\_antitone} & $\Gamma$ is antitone \\
 & \lean{stable\_subset\_wfUpperC} & stable models lie in the well-founded window \\
 & \lean{stableModelsWF\_correct} & searching the window is complete \\
Modularity & \lean{splitting\_theorem} & Lifschitz--Turner \\
Constraints & \lean{stable\_constraints\_iff} & constraints only remove answer sets \\
Disjunctive & \lean{dstable\_iff\_stable} & conservative extension \\
Grounding & \lean{mem\_ground\_iff}, \lean{ground\_complete} & grounding is exact \\
 & \lean{safe\_head\_args} & safety \\
Certificates & \lean{stable\_of\_derivation} & a passing certificate plus modelhood \\
 & \lean{not\_stable\_of\_not\_enumerated} & exhaustiveness by evaluation \\
Renaming & \lean{stable\_mapAtoms} & invariance under injective renaming \\
\bottomrule
\end{tabular}}
\end{center}

\paragraph{Two further theorems.} The monotone/antimonotone split that makes
cardinality bounds encodable in here-and-there logic is proved as a theorem
(\lean{htEval\_atLeastW}, \lean{htEval\_atMostW}); and
Ferraris' encoding of an \emph{arbitrary} aggregate~\cite{Fer05} --- including
parity, \lean{\#count = k}, and negative weights --- is shown to be evaluated in
both worlds (\lean{eval\_aggFormula}, \lean{htEval\_aggFormula}).

\paragraph{The window closes.} On a stratified or positive program the
well-founded window~\cite{VdG91,Gelder93} collapses and no search is performed: candidate
counts go from 8 to 1 and from 4 to 1 on the two standard examples in the suite.
On a genuine choice the window stays open, as it must.

\section{Prior work and the scope of the claim}

\paragraph{Prior art.} Two unpublished artefacts cover the here-and-there and
equilibrium layer, and both predate this development.

\begin{itemize}
  \item \emph{here-and-there-agda} (J.~Heuer, Agda, 2021--2025)
        \url{https://github.com/janheuer/here-and-there-agda}. Here-and-there and
        equilibrium models, the Ferraris reduct on arbitrary formulas, and
        strong equivalence. Its strong-equivalence file proves that HT
        equivalence implies strong equivalence and stops; the converse is a
        commented-out sketch marked incomplete.
  \item \emph{ht\_asp\_lean} (R.~Proeckl, Lean~4, 2026)
        \url{https://github.com/RoProe/ht_asp_lean}. Accompanies a bachelor's
        thesis; its main theorem relates stable and equilibrium models for
        normal, non-disjunctive programs over an arbitrary atom type, over
        Mathlib. That is our \lean{equilibrium\_iff\_stable}, in the same
        prover, four months earlier.
\end{itemize}

Neither is accompanied, as far as we can determine, by a publication; neither
covers the completion, loop formulas, modularity, disjunctive programs,
extensions, grounding, certificates, or executable solving.

\paragraph{The claim.} To our knowledge this is the first \emph{published}
mechanisation of the stable-model semantics that covers the full chain and is
executable and cross-checked against a solver. The differences are:
(i) the layers above here-and-there/equilibrium;
(ii) both directions of strong equivalence;
(iii) executability with a solver cross-check;
(iv) the two further theorems of Section~3.

\paragraph{Related mechanised work, different in kind.} Verification
\emph{of} ASP programs (e.g.\ Hansen~\cite{Han22}) reasons about properties of
programs within a proof assistant, but does not mechanise the semantics itself.
Schubert and Urzyczyn's constructive proof search for first-order
ASP~\cite{SU18} is proof theoretic and not mechanised.

\section{Availability}

The development is available at \url{https://github.com/pudumagico/LeanASP}
under the Apache License 2.0. Reproduction:
\begin{lstlisting}
lake build                # builds and runs the test suite (#guard/example)
./scripts/crosscheck.sh   # compares answer sets with clingo
\end{lstlisting}
\lean{lake build} is the test suite: every \lean{\#guard} and
\lean{example} must elaborate, and no proof may use \lean{sorry}. Only
\lean{elan} and Lean~4 are needed; \lean{clingo} serves the cross-check alone.

\section{Conclusion}

\textsc{LeanASP} contains no new results: it mechanises the stable-model
semantics and its standard characterisations, executable throughout and
cross-checked against \lean{clingo}. It is meant
to be used --- as a reference for the definitions, as a testbed for encodings,
or as a starting point for further formalisation in answer set programming.

The development, its test suite and the cross-check script are at
\url{https://github.com/pudumagico/LeanASP} under the Apache License 2.0.
Comments and corrections are welcome.

\end{document}